\documentclass[letterpaper]{article} 
\usepackage{aaai2027} 
\usepackage[hyphens]{url} 
\usepackage{graphicx} 
\usepackage{natbib} 
\usepackage{caption} 
\usepackage{microtype}
\usepackage{booktabs}
\usepackage{multirow}
\usepackage{array}
\usepackage{makecell}
\usepackage{xcolor}
\newcommand{\crcchange}[1]{#1}
\usepackage{enumitem}
\usepackage{amsmath,amssymb}
\usepackage{algorithm}
\usepackage{algpseudocode}
\usepackage{tikz}
\usepackage{cleveref}
\usepackage{xspace}

\usetikzlibrary{arrows.meta,positioning,fit,calc,shapes.geometric}

\newcommand{\method}{RoMem\xspace}

\newcommand{\mem}{\mathcal{M}}

\newcommand{\tb}[1]{{\small #1}}
\newcommand{\bestcell}[1]{\tb{\textbf{#1}}}
\newcommand{\secondcell}[1]{\tb{\underline{#1}}}

\title{RoMem: Role-Owned Memory with Collaboration Traces for Multi-Agent Systems}

\author{
    Yuanyuan Liu,
    Zhenbo Fu,
    Chaoyi Chen,
    Qiange Wang,
    Yanfeng Zhang\corresponding
}
\affiliations{
    School of Computer Science and Engineering,
    Northeastern University, Shenyang 110819, China\\
    \{liuyy20, fuzb, chency6\}@mails.neu.edu.cn; \{wangqg, zhangyf\}@mail.neu.edu.cn
}

\nocopyright
\begin{document}
\maketitle

\begin{abstract}
LLM-based multi-agent systems (MAS) solve complex tasks through role specialization and collaboration, but continual improvement requires reusing past collaborative experience. Existing MAS memory designs are commonly shared, role-aware, or decentralized, yet many still organize memory around task- or episode-level histories. This creates a structural mismatch with how MAS collaborative experience is generated: it emerges from agent-owned structured records connected by communication, handoffs, feedback, and dependencies. We propose \method, a role-owned memory framework that aligns memory organization with this collaborative generation process. \method stores agent-produced records in owner-specific raw memory pools, represents collaboration traces with a SegmentGraph, and evolves recurring patterns into private, pairwise, and subteam insights. During retrieval, complete raw records remain directly accessible only to their owners, while graph-hop retrieval exposes controlled graph views and scoped insights for role-aware memory augmentation. Experiments on MARBLE/MultiAgentBench and G-Memory show that \method achieves the highest overall average score of \textbf{67.94}, outperforming the strongest baseline by \textbf{5.69 points}. Across nine framework-task settings under AutoGen, DyLAN, and MacNet, \method obtains the \textbf{best result in eight cases} while maintaining favorable runtime-token trade-offs. These results suggest that MAS memory should preserve record ownership, collaboration structure, and evidence-grounded reusable experience.
\end{abstract}

\section{Introduction}

\begin{figure}[!t]
    \centering
    \includegraphics[width=0.94\columnwidth]{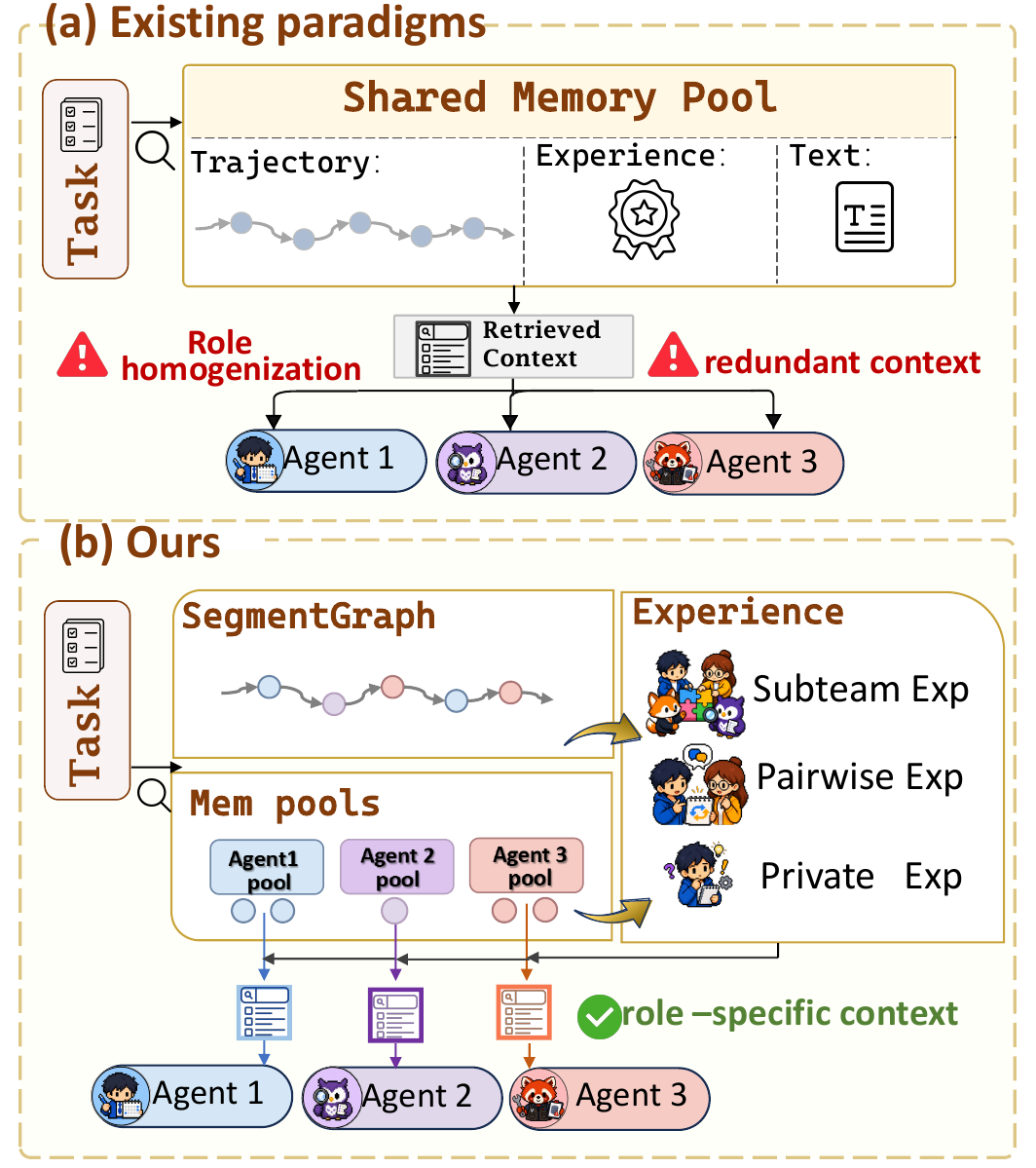}
    \caption{Shared memory returns common context to agents. RoMem uses role-owned records and collaboration traces for role-specific retrieval.}
    \label{fig:intro-comparison}
\end{figure}



Memory has become a fundamental capability for LLM agents, enabling them to accumulate experience and continuously improve across tasks~\cite{generativeagents2023,reflexion2023,memorybank2024,memgpt2023,mem02025,memgas2025,memguide2025,gam2025}. Unlike retrieval-augmented generation (RAG), which augments reasoning with external knowledge~\cite{rag2020}, agent memory focuses on the evolution of internal knowledge through long-term experience accumulation, reflection, and reuse. Consequently, early memory research has progressed from simply retrieving historical interactions to abstracting and reusing experience across multiple trials~\cite{awm2024,memskill2026,trace2skill2026,storageexperience2026}. However, these advances have been developed primarily for single-agent settings, where memories are naturally organized along a largely linear execution trajectory generated by a single agent, with observations, decisions, actions, and feedback evolving sequentially toward a unified task objective. In contrast, the multi-agent system (MAS) produces a significantly larger and more intertwined memory repository, where the local observations, decisions, and actions of heterogeneous agents are interleaved with inter-agent communication, task handoffs, intermediate artifacts, and dependency relations~\cite{marble2025,multiagentmemoryarch2026}.
As collaboration proceeds, such histories accumulate rapidly, making retrieved memories less likely to match an individual agent's current role and execution state, and thus less useful for its subsequent decisions. Therefore, memory mechanisms designed around a single linear trajectory are difficult to extend directly to MAS.

\crcchange{We group existing MAS memory systems into three broad categories based on how collaborative histories are stored and exposed to agents: shared-memory, view-based, and decentralized systems.} Shared-memory methods store complete collaborative histories in a global memory pool, preserving broad cross-agent context but potentially exposing individual agents to irrelevant or redundant information from other roles~\cite{gmemory2025}. To reduce such overexposure, view-based methods retain shared task histories while constructing role-aware or topology-aware retrieval views for different agents~\cite{latentmem2026,rcrrouter2025}. However, differentiation is introduced mainly during retrieval or context construction, so redundant cross-role information may still interfere with role-specific reasoning. Decentralized methods instead store memories in separate agent-local pools, avoiding unrestricted global sharing but potentially duplicating complete episodes across agents or fragmenting the dependencies among local records~\cite{llmamem2026,decentmem2026}.

The key limitation of existing MAS memory systems is that their memory organization is not fully aligned with the structure of MAS collaboration. MAS collaboration produces two interdependent types of information: ownership, i.e., which agent produced each record, and connectivity, i.e., how records produced by different agents depend on, respond to, or influence one another. However, existing methods typically encapsulate both types of information within coarse task- or episode-level memory units, making ownership and connectivity implicit rather than explicit in memory organization. 
For example, in collaborative programming, a planning agent generates subgoals for a coding agent, and a testing agent provides feedback on the implementation. With complete episodes as memory units, retrieving coding experience also brings in planning and testing records, introducing irrelevant context and blurring role boundaries. With only isolated local histories, the coding agent may retrieve a similar implementation without knowing whether it was accepted or revised after feedback, risking reuse of failed records. MAS memory should therefore explicitly preserve both local records and their collaborative relations.

In this work, we propose \method, a role-owned memory framework for MAS that preserves record ownership and cross-agent connectivity, enabling role-specific retrieval and coordination-aware experience reuse. \crcchange{Figure~{\ref{fig:intro-comparison}} contrasts shared task-level memory with RoMem's organization of role-owned records and collaboration traces.} Rather than using a complete collaborative episode as the basic memory unit, \method organizes collaborative history into agent-owned local records and explicit relations among them. This design is realized through three components. First, \textbf{role-owned raw memory} stores each structured execution record under the agent that produced it. This preserves role-specific experience at the storage stage and enables each agent to directly access historical experience relevant to its own role, without filtering from complete joint episodes. Second, \textbf{SegmentGraph} builds a typed graph over records, where edges represent dependency, handoff, and feedback relations. It recovers relevant collaborative context through lightweight graph-neighbor views, while avoiding direct sharing of complete raw memories across agents. Third, \textbf{multi-scope insights} evolve recurring private, pairwise, and subteam collaboration patterns into reusable experience while preserving their evidence sources. Compared with concrete raw histories, these insights are more abstract, compact, and instructive, while remaining traceable to specific collaborative evidence. Together, these components enable \method to support role-specific retrieval and coordination-aware experience reuse, while avoiding the overexposure of global shared memory and the fragmentation of isolated local memory.


Our contributions are summarized as follows:
\begin{itemize}[leftmargin=*]
    \item {We uncover a structural bottleneck in existing MAS memory systems: coarse task- or episode-level memory units blur record ownership and cross-agent relations in distributed collaboration.}
    
   \item {We propose \method, a role-owned memory framework that stores records under their producing agents, explicitly models cross-agent collaboration through SegmentGraph, and derives evidence-grounded multi-scope insights.}

   \item {We evaluate \method across multiple MAS frameworks and benchmarks, achieving the highest overall average score of 67.94 and the best result in eight out of nine cross-framework settings.}


    
\end{itemize}

\section{Related Work}

 \textbf{Single-agent memory and experience evolution.} Prior work develops long-term storage, retrieval, and reflection over individual-agent histories~\cite{generativeagents2023,memorybank2024,reflexion2023,memgpt2023,mem02025,secom2025,memgas2025}. Recent methods abstract workflows or trajectory lessons into reusable skills~\cite{awm2024,memskill2026,trace2skill2026,storageexperience2026}, although experience detached from concrete evidence may be ignored or misused~\cite{faithful2026}. These methods primarily organize memory along a single agent's execution history.

\noindent\textbf{Memory in multi-agent systems.} G-Memory and MemIndex construct task-level graph or indexed memories, while MemCollab distills shared collaborative experience~\cite{gmemory2025,memindex2025,memcollab2026}. LEGOMem separates full-task and role-specific procedural memories, while LatentMem constructs role-aware views~\cite{legomem2026,latentmem2026}. LLMA-Mem equips agents with local episodic and procedural stores, whereas DECENTMEM maintains agent- and stage-specific compact fragments~\cite{llmamem2026,decentmem2026}.
Other work studies topology-dependent memory leakage~\cite{topology2026}, memory access control~\cite{multiagentmemoryarch2026}, communication optimization~\cite{optima2025}, failure modes~\cite{mast2025}, and failure attribution~\cite{whoandwhen2025,aegis2026,chief2026}.

\begin{figure*}[t]
    \centering
    \includegraphics[width=0.92\textwidth]{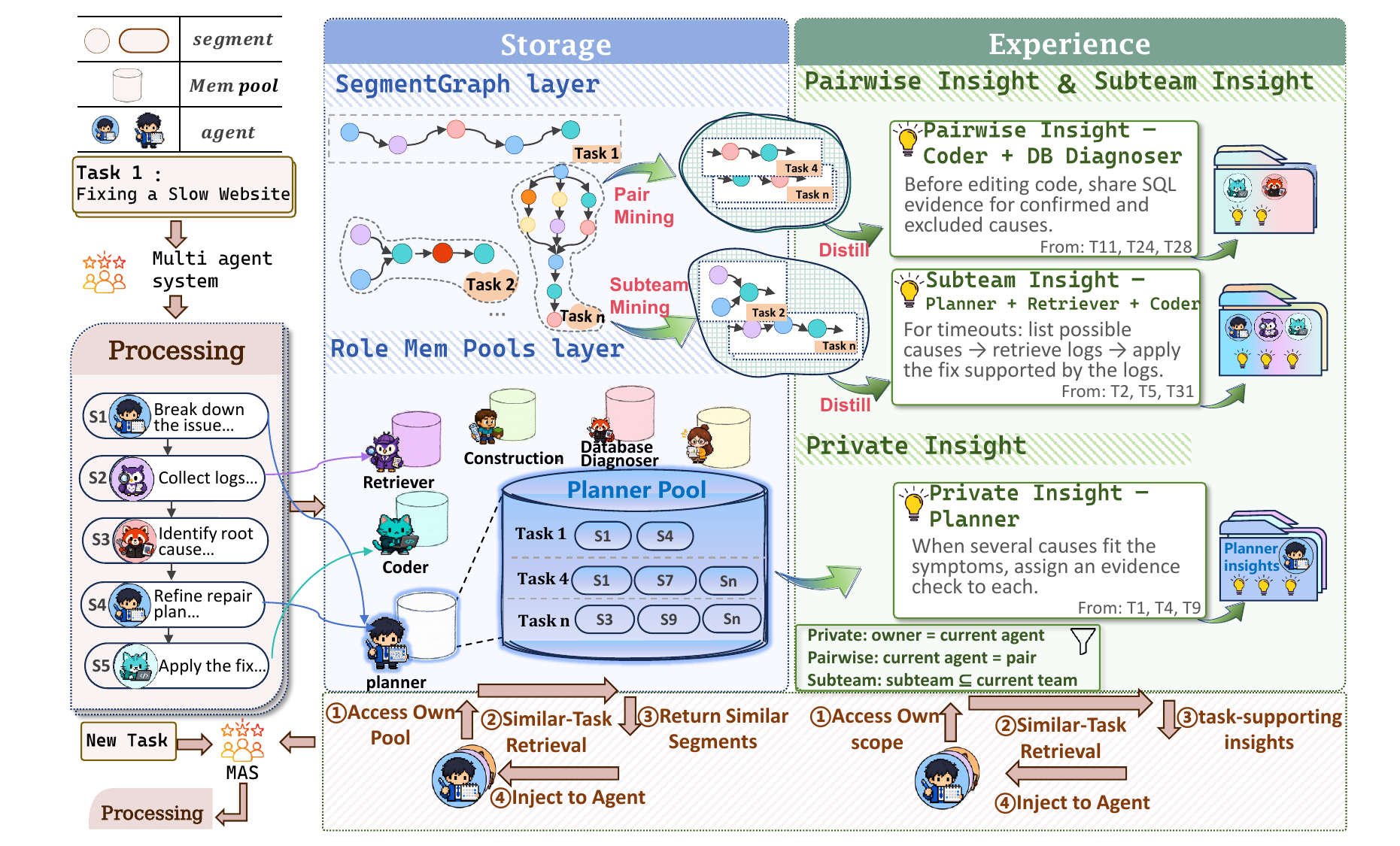}
    \caption{Overview of \method. Role-owned segments are stored in owner-specific pools and linked by task-level SegmentGraphs, while recurring private, pairwise, and subteam patterns evolve into scope-matched insights for future tasks.}
    \label{fig:method-overview}
\end{figure*}

\section{Preliminaries}

\subsection{Multi-Agent Task Execution}
We consider a task-solving multi-agent system with a set of role-specialized agents $\mathcal{A}=\{a_1,\ldots,a_N\}$, where each agent $a_i$ is assigned a role $\rho_i$. Given a task $q$, a subset $\mathcal{A}^q\subseteq\mathcal{A}$ participates in its execution~\cite{autogen2023,metagpt2024,marble2025}.

Rather than treating the resulting experience as a single monolithic trajectory, we represent the execution of task $q$ as
\begin{equation}
\mathcal{E}^q=(S^q,\mathcal{R}^q,y^q),
\end{equation}
where $S^q=\{s_1^q,\ldots,s_{m^q}^q\}$ contains the task's structured execution records, $\mathcal{R}^q$ contains their collaboration-induced relations, and $y^q$ denotes optional task-level outcome feedback.

Each record $s\in S^q$ corresponds to an event- or step-level unit of MAS execution~\cite{memindex2025}. It is produced by an owner agent $\operatorname{owner}(s)\in\mathcal{A}^q$ and contains structured execution content and lightweight metadata. For agent $a_i$, its owned records are
\begin{equation}
S_i^q=\{s\in S^q\mid \operatorname{owner}(s)=a_i\}.
\end{equation}
The relations in $\mathcal{R}^q$ capture communication, handoff, dependency, feedback, and failure propagation, while metadata preserves execution order~\cite{mast2025,whoandwhen2025,aegis2026,chief2026}. This separates record ownership from cross-agent collaboration structure.

\subsection{Memory-Augmented MAS Setting}
We study memory-augmented MAS under a continual-task setting~\cite{storageexperience2026,llmamem2026,decentmem2026}. Let $\mathcal{H}^{1:K}=\{\mathcal{E}^1,\ldots,\mathcal{E}^K\}$ denote historical task executions. For a new task $q'$, a memory mechanism derives auxiliary information from $\mathcal{H}^{1:K}$ and provides it to relevant participating agents.

The goal is to reuse past collaborative experience while preserving record ownership, cross-agent relations, and evidence grounding. We next instantiate this setting with \method.

\section{\method}

\subsection{Framework Overview}
As illustrated in Figure~\ref{fig:method-overview}, \method is a role-owned memory framework that organizes MAS experience through three complementary structures: role-owned raw memory, task-level SegmentGraphs, and multi-scope insights. We use \emph{segment} to refer to an agent-owned structured execution record $s\in S^q$.

Given a completed task execution $\mathcal{E}^q=(S^q,\mathcal{R}^q,y^q)$, \method dispatches each segment to the raw-memory pool of its producing agent and constructs a task-level SegmentGraph to preserve collaborative relations among segments. Across historical task executions $\mathcal{H}^{1:K}$, \method further evolves recurring agent-specific and collaborative patterns into private, pairwise, and subteam insights. The overall transformation is

\begin{align}
\mathcal{E}^q &\rightarrow
\big(\Delta \mem^{\mathrm{raw},q}, G_{\mathrm{seg}}^q\big), \\
\mathcal{H}^{1:K} &\rightarrow
\big(\mathcal{I}^{\mathrm{pri}}, \mathcal{I}^{\mathrm{pair}}, \mathcal{I}^{\mathrm{sub}}\big).
\end{align}
Here, $\Delta\mem^{\mathrm{raw},q}=\{\Delta\mem_i^{\mathrm{raw},q}\}_{a_i\in\mathcal{A}^q}$ denotes the owner-specific segments added from task $q$, while $G_{\mathrm{seg}}^q$ organizes $S^q$ using typed relations from $\mathcal{R}^q$.

Together, these structures separate original evidence, collaboration structure, and reusable experience rather than flattening them into a shared task-level memory. Complete raw segment content remains owner-only, while graph-hop retrieval exposes controlled neighbor views derived from related segments.

\subsection{Role-Owned Raw Memory Construction}
Each event- or step-level segment is represented in raw memory as
\begin{equation}
s =
\begin{aligned}
(&\mathrm{segment\_id}, \mathrm{task}, \mathrm{owner}, \mathrm{type},\\
 &\mathrm{input}, \mathrm{process}, \mathrm{output},
 \mathrm{feedback}, \mathrm{meta}),
\end{aligned}
\end{equation}
where $\mathrm{task}=q$ identifies the task and $\mathrm{owner}=\operatorname{owner}(s)$ identifies the agent that produced the segment. The fields $\mathrm{input}$, $\mathrm{process}$, and $\mathrm{output}$ retain the structured execution content, while $\mathrm{type}$ and $\mathrm{feedback}$ describe the event type and associated outcome or error signals. The field $\mathrm{meta}$ stores lightweight execution and provenance metadata.

For agent $a_i$, \method dispatches its owned segments to the corresponding raw-memory pool:
\begin{align}
\Delta \mem_i^{\mathrm{raw},q}
&=
S_i^q, \\
\mem_i^{\mathrm{raw}}
&\leftarrow
\mem_i^{\mathrm{raw}}
\cup
\Delta \mem_i^{\mathrm{raw},q}.
\end{align}
Direct access to complete raw segment content is restricted to its producing agent:
\begin{equation}
\mathrm{DirectAccess}_{\mathrm{raw}}(a_i,s)
=
\mathbb{I}[\operatorname{owner}(s)=a_i].
\label{eq:direct_raw_access}
\end{equation}
\noindent This restriction applies to direct retrieval of complete raw content. Non-owner agents cannot read the full raw entry, but they may receive controlled derived information through graph-routed neighbor views or scope-matched insights.

When a segment contains long outputs or artifacts, its raw entry stores an evidence-preserving brief and an artifact pointer for owner-side recovery. Thus, each agent retains only its produced raw segments, while cross-agent dependencies are stored separately in SegmentGraph.

\subsection{SegmentGraph Construction}
Role-owned storage preserves record attribution, but does not by itself capture how records produced by different agents depend on one another~\cite{magma2026,graphmemorysurvey2026}. For each task $q$, \method constructs a task-level typed directed SegmentGraph:
\begin{equation}
G_{\mathrm{seg}}^q=(V^q,B^q),
\end{equation}
with node set
\begin{equation}
V^q=\{v_s \mid s\in S^q\}.
\end{equation}
Each node $v_s$ retains the segment identifier, owner, event type, temporal metadata, and a pointer to the corresponding owner-held raw entry, rather than duplicating its complete raw content.

The graph edges are typed directed relations:
\begin{equation}
B^q \subseteq V^q \times \mathcal{T}_{\mathrm{rel}} \times V^q,
\end{equation}
where an edge $(v_{s_u},\tau,v_{s_v})$ indicates that segment $s_u$ influences segment $s_v$ through relation type $\tau$. These edges are instantiated primarily from explicit execution signals, such as message routing, task handoffs, artifact dependencies, and feedback links; LLM-based relation classification is used only for implicit dependencies not exposed by these signals.
The relation vocabulary includes dependency, communication, handoff, feedback, and failure propagation, capturing how one segment supplies information to, transfers responsibility to, evaluates, or affects the downstream execution of another.

\subsection{Multi-Scope Insight Evolution}
Raw segments preserve original evidence, and SegmentGraph preserves collaboration structure. However, they remain too detailed and execution-specific to serve directly as reusable memory across tasks~\cite{awm2024,memskill2026,trace2skill2026,faithful2026,storageexperience2026}. 
\crcchange{RoMem distills this evidence into insights scoped to the participants needed to apply them: private insights guide individual actions, pairwise insights support handoffs and feedback, and subteam insights guide task allocation and workflow coordination:}
\begin{equation}
\mathcal{I}=\mathcal{I}^{\mathrm{pri}}\cup \mathcal{I}^{\mathrm{pair}}\cup \mathcal{I}^{\mathrm{sub}}.
\end{equation}

Each insight is represented as
\begin{equation}
\iota=
\begin{aligned}[t]
(&\mathrm{content}, \mathrm{scope}, \mathrm{trigger},\\
 &\mathrm{recommendation}, \mathrm{evidence},\\
 &\mathrm{confidence}, \mathrm{support}),
\end{aligned}
\end{equation}
where $\mathrm{content}$ summarizes the reusable experience, $\mathrm{scope}$ specifies the agents to which the insight can be exposed, $\mathrm{trigger}$ describes when it should be retrieved, and $\mathrm{recommendation}$ states the suggested future behavior. The field $\mathrm{evidence}$ links the insight to supporting evidence, $\mathrm{confidence}$ reflects the strength of this support, and $\mathrm{support}$ stores evidence and usage statistics. Here, $\mathrm{EvidencePack}(\cdot)$ denotes a scope-authorized collection of segment identifiers, controlled briefs, typed relations, task outcomes, and artifact pointers, rather than unrestricted raw segment content.

Insight evolution is not a one-shot summarization step. Rather than refreshing insights after every task, \method accumulates evidence and performs insight evolution every $B$ completed tasks, with $B=5$ in our experiments. For a scope $C$, \method first extracts a candidate insight from its evidence pack and then validates whether the candidate is evidence-supported, reusable beyond a single task instance, and consistent with the declared private, pairwise, or subteam scope:
\begin{equation}
\hat{\iota}=\mathrm{Extract}(\mathrm{EvidencePack}(C,\mathcal{H}^{1:K})).
\end{equation}
After validation, \method inserts $\hat{\iota}$ as a new insight or merges it with a compatible one while preserving supporting evidence and confidence statistics:
\begin{equation}
\mathcal{I}_C \leftarrow \mathrm{Evolve}(\mathcal{I}_C,\hat{\iota}).
\end{equation}

The three scopes differ mainly in how their evidence packs are formed. Private insights use owner-held segments from a single agent and capture behaviors that the agent can observe and control. Pairwise insights use interaction fragments between two agents and capture communication, handoff, feedback, and verification patterns. Subteam insights use recurring graph patterns involving three or more agents and capture workflow-level coordination. For example, when boundary inputs repeatedly cause tests to fail, a private insight can guide the developer to check those inputs before submitting a patch. A pairwise insight can guide the tester to include the failing input when reporting the issue to the developer. A subteam insight can capture the sequence the three agents reuse: the developer submits the patch, the reviewer checks it, and the tester reruns the failing case. In all cases, accepted insights are stored with evidence identifiers, keeping compact experience grounded in scoped historical evidence rather than flat trajectory summaries.

\subsection{Role-Aware Retrieval and Memory Augmentation}
For a new task $q'$, each agent receives a memory context
matched to its identity, role, and current collaboration
scope:
\begin{equation}
\begin{aligned}
R_i(q')={}&R_i^{\mathrm{raw}}(q')\cup R_i^{\mathrm{graph}}(q')\\
&{}\cup R_i^{\mathrm{pri}}(q')\cup R_i^{\mathrm{pair}}(q')
\cup R_i^{\mathrm{sub}}(q').
\end{aligned}
\end{equation}
Here $R_i^{\mathrm{raw}}$ is retrieved from the agent's own
raw-memory pool under the direct-access restriction in
Eq.~\ref{eq:direct_raw_access}. $R_i^{\mathrm{graph}}$
contains controlled relation-labeled views obtained by
expanding from retrieved private seed segments over relevant
SegmentGraph links within a bounded number of hops. These
views may include segment identifiers, owners, event types,
relation types, content briefs, outcomes, and evidence
pointers, but not complete non-owner raw content.
$R_i^{\mathrm{pri}}$ contains private insights scoped to
$a_i$, $R_i^{\mathrm{pair}}$ contains pairwise insights whose
scope matches $a_i$ and a current collaborator, and
$R_i^{\mathrm{sub}}$ contains subteam insights matched to the
active subteam. Thus, \method avoids injecting a uniform
memory context into all agents and routes memory by role,
ownership, and collaboration scope.
Most settings use private-record top-$k=2$ and two-hop graph
expansion, with small independent top-$k$ budgets for scoped
insights; exceptions and full settings are reported in Appendix~C.

\subsection{Post-Task Memory Update}
Algorithm~\ref{alg:post_task_update} updates raw segments and SegmentGraphs after each task, and evolves insights every $B$ completed tasks.

\begin{algorithm}[!t]
\caption{Two-Timescale Memory Update}
\label{alg:post_task_update}
\begin{algorithmic}[1]
\Require Task execution $\mathcal{E}^q=(S^q,\mathcal{R}^q,y^q)$
\Require Raw memories $\{\mem_i^{\mathrm{raw}}\}$; graphs $\mathcal{G}_{1:K}$; insights $\mathcal{I}$
\Require Task outcomes $\mathcal{Y}_{1:K}=\{y^1,\ldots,y^K\}$
\Require Insight evolution interval $B$
\Ensure Updated raw memories, graphs, outcomes, and insights
\State $\{\Delta \mem_i^{\mathrm{raw},q}\}_{a_i\in\mathcal{A}^q}\gets \mathrm{DispatchToOwners}(S^q)$
\For{each $a_i\in\mathcal{A}^q$}
    \State $\mem_i^{\mathrm{raw}}\gets \mem_i^{\mathrm{raw}}\cup\Delta \mem_i^{\mathrm{raw},q}$
\EndFor
\State $G_{\mathrm{seg}}^q\gets \mathrm{BuildGraph}(S^q,\mathcal{R}^q)$
\State $\mathcal{G}_{1:K+1}\gets \mathcal{G}_{1:K}\cup\{G_{\mathrm{seg}}^q\}$
\State $\mathcal{Y}_{1:K+1}\gets \mathcal{Y}_{1:K}\cup\{y^q\}$
\If{$(K+1)\bmod B=0$}
    \State $\mathcal{P}\gets \mathrm{BuildEvidencePacks}($
    \Statex \hspace{\algorithmicindent}$\{\mem_i^{\mathrm{raw}}\},\mathcal{G}_{1:K+1},\mathcal{Y}_{1:K+1})$
    \For{each scope-authorized evidence pack $P_C\in\mathcal{P}$}
        \State $\hat{\iota}\gets \mathrm{ExtractInsight}(P_C)$
        \If{$\mathrm{Validate}(\hat{\iota},P_C)$}
            \State $\mathcal{I}_C\gets \mathrm{Evolve}(\mathcal{I}_C,\hat{\iota})$
        \EndIf
    \EndFor
\EndIf
\State \Return $\{\mem_i^{\mathrm{raw}}\}$, $\mathcal{G}_{1:K+1}$,
\Statex \hspace{\algorithmicindent}$\mathcal{Y}_{1:K+1}$, $\mathcal{I}$
\end{algorithmic}
\end{algorithm}

Full specifications for segment/edge construction, insight evolution, and retrieval budgets are provided in Appendix~C.

\begin{table*}[t]
\centering
\setlength{\tabcolsep}{2.2pt}
\renewcommand{\arraystretch}{1.05}
{\small
\begin{tabular*}{\textwidth}{@{\extracolsep{\fill}}llcccccccccccc@{}}
\toprule
\multirow{2}{*}{\textbf{Mem.}} &
\multirow{2}{*}{\textbf{Method}} &
\multicolumn{2}{c}{\textbf{Coding}} &
\multicolumn{2}{c}{\textbf{Research}} &
\multicolumn{2}{c}{\textbf{Database}} &
\multicolumn{2}{c}{\textbf{Bargaining}} &
\textbf{ALF} & \textbf{PDDL} & \textbf{FEV.} & \multirow{2}{*}{\textbf{Avg.}} \\
\cmidrule(lr){3-4}\cmidrule(lr){5-6}\cmidrule(lr){7-8}\cmidrule(lr){9-10}
& & \tb{TS} & \tb{CS} & \tb{TS} & \tb{CS} & \tb{TS} & \tb{CS} & \tb{TS} & \tb{CS} & \tb{Score} & \tb{Score} & \tb{Score} & \\
\midrule
\tb{No Mem.} & \tb{No Mem.} & \tb{53.20} & \tb{68.91} & \tb{72.87} & \tb{42.02} & \tb{38.00} & \tb{51.10} & \tb{82.07} & \tb{84.00} & \secondcell{48.51} & \tb{23.33} & \tb{67.16} & \tb{57.38} \\
\cmidrule(lr){1-14}
\multirow{2}{*}{\tb{Shared}}
& \tb{MetaGPT} & \tb{53.65} & \tb{60.72} & \tb{75.20} & \tb{43.25} & \tb{44.00} & \tb{45.57} & \tb{84.13} & \tb{78.30} & \tb{44.78} & \tb{26.67} & \tb{69.40} & \tb{56.88} \\
& \tb{G-Memory} & \tb{53.65} & \tb{66.02} & \tb{72.40} & \secondcell{44.88} & \tb{50.00} & \tb{44.20} & \secondcell{85.07} & \tb{90.96} & \tb{40.30} & \tb{25.00} & \tb{70.15} & \tb{58.42} \\
\cmidrule(lr){1-14}
\tb{Role-view} & \tb{LEGOMem} & \secondcell{55.45} & \bestcell{77.00} & \tb{73.60} & \tb{42.49} & \tb{60.00} & \secondcell{54.90} & \tb{83.87} & \tb{79.20} & \tb{39.55} & \secondcell{28.33} & \tb{64.93} & \tb{59.94} \\
\cmidrule(lr){1-14}
\tb{Local} & \tb{DECENTMEM} & \tb{54.34} & \secondcell{75.45} & \secondcell{75.27} & \tb{42.35} & \secondcell{70.00} & \tb{46.50} & \tb{84.13} & \secondcell{92.13} & \tb{47.01} & \tb{26.67} & \secondcell{70.90} & \secondcell{62.25} \\
\cmidrule(lr){1-14}
\tb{\textbf{Role-owned}} & \tb{\textbf{\method{}}} & \bestcell{62.00} & \tb{68.92} & \bestcell{76.67} & \bestcell{57.84} & \bestcell{74.00} & \bestcell{56.40} & \bestcell{85.14} & \bestcell{93.68} & \bestcell{63.43} & \bestcell{31.67} & \bestcell{77.61} & \bestcell{67.94} \\
\bottomrule
\end{tabular*}
}
\caption{Main results across memory organization paradigms. We report Task Score (TS) and Coordination Score (CS) on MARBLE/MultiAgentBench, and native task scores \crcchange{under AutoGen} on G-Memory benchmarks. \crcchange{Avg. is the unweighted mean of the 11 reported metrics.} Best results are bolded and second-best results are underlined.}
\label{tab:main_comparison}
\end{table*}

\section{Experiments}

\paragraph{Datasets.} We evaluate \method{} on MARBLE/MultiAgentBench~\cite{marble2025} and the G-Memory benchmark~\cite{gmemory2025}. From MARBLE, we select Coding, Research, Database, and Bargaining to assess Task Score (TS) and Coordination Score (CS) in collaborative MAS. From G-Memory, we select ALFWorld~\cite{alfworld2021}, PDDL from AgentBoard~\cite{agentboard2024}, and FEVER~\cite{fever2018} to evaluate memory reuse on tasks spanning embodied decision-making, symbolic planning, and factual verification.

\paragraph{Baselines.} We compare \method{} with representative MAS memory organizations: No Memory, shared-memory methods including MetaGPT~\cite{metagpt2024} and G-Memory~\cite{gmemory2025}, role-view shared memory represented by LEGOMem~\cite{legomem2026}, and local/decentralized memory represented by DECENTMEM~\cite{decentmem2026}.
\paragraph{MAS Setups and LLM Backbone.} \crcchange{We follow MARBLE's execution protocol and use task-specific AutoGen~\mbox{\cite{autogen2023}}, DyLAN~\mbox{\cite{dylan2023}}, and MacNet~\mbox{\cite{macnet2025}} workflows for G-Memory tasks. Main comparisons use DeepSeek-V4-Flash with matched tasks, task order, roles, prompts, workflows, and interaction budgets. Baselines retain their memory mechanisms and default retrieval settings without per-task tuning. Each task is evaluated before its records enter memory, allowing retrieval only from earlier tasks. Segments and SegmentGraphs are updated after each task, and insights every five tasks. Implementation and evaluation details are provided in Appendices~B, C, and~M.}


\paragraph{Main Results.} Table~\ref{tab:main_comparison} compares \method{} with different memory organization paradigms across MARBLE/MultiAgentBench and G-Memory tasks.
Overall, \method{} achieves the highest average score of 67.94, outperforming the strongest baseline DECENTMEM by 5.69 points. On G-Memory, \method{} ranks first on all three tasks, improving over the strongest baseline by 14.92, 3.34, and 6.71 points on ALFWorld, PDDL, and FEVER, respectively. On MARBLE/MultiAgentBench, it achieves the best TS on all four tasks and the best CS on three of them, with notable gains of 6.55 points on Coding TS and 12.96 points on Research CS. These results show that role-owned memory improves task completion across heterogeneous tasks while retaining strong coordination quality. \crcchange{Comparisons with LatentMem~\mbox{\cite{latentmem2026}} and MemCollab~\mbox{\cite{memcollab2026}}, along with additional results using Qwen3.8 Flash and GPT-5.6 Luna, are provided in Appendices~F and~G, respectively.}

\paragraph{Cross-Framework Generalization.} \crcchange{We evaluate memory methods under AutoGen~\mbox{\cite{autogen2023}}, DyLAN~\mbox{\cite{dylan2023}}, and MacNet~\mbox{\cite{macnet2025}}, representing conversation-based orchestration, dynamic interaction, and graph-based coordination, respectively.}
\begin{table}[t]
\centering
\setlength{\tabcolsep}{2.2pt}
\renewcommand{\arraystretch}{1.08}
{\small
\begin{tabular*}{\columnwidth}{@{\extracolsep{\fill}}llcccc@{}}
\toprule
\textbf{Frm.} & \textbf{Method} & \textbf{ALF} & \textbf{PDDL} & \textbf{FEV} & \textbf{Avg.} \\
\midrule
\multirow{5}{*}{\tb{Auto.}}
& \tb{No Mem.} & \secondcell{48.51} & \tb{23.33} & \tb{67.16} & \tb{46.33} \\
& \tb{G-Mem. (Shared)} & \tb{40.30} & \tb{25.00} & \tb{70.15} & \tb{45.15} \\
& \tb{LEGOMem (Role-view)} & \tb{39.55} & \secondcell{28.33} & \tb{64.93} & \tb{44.27} \\
& \tb{DECENT. (Local)} & \tb{47.01} & \tb{26.67} & \secondcell{70.90} & \secondcell{48.19} \\
& \tb{RoMem (ours)} & \bestcell{63.43} & \bestcell{31.67} & \bestcell{77.61} & \bestcell{57.57} \\
\midrule
\multirow{5}{*}{\tb{DyLAN}}
& \tb{No Mem.} & \tb{55.22} & \tb{31.67} & \tb{64.93} & \tb{50.61} \\
& \tb{G-Mem. (Shared)} & \secondcell{56.72} & \secondcell{33.33} & \tb{65.67} & \secondcell{51.91} \\
& \tb{LEGOMem (Role-view)} & \tb{50.75} & \tb{31.67} & \secondcell{69.40} & \tb{50.61} \\
& \tb{DECENT. (Local)} & \tb{55.97} & \tb{26.67} & \tb{44.03} & \tb{42.22} \\
& \tb{RoMem (ours)} & \bestcell{64.18} & \bestcell{43.33} & \bestcell{71.64} & \bestcell{59.72} \\
\midrule
\multirow{5}{*}{\tb{Mac.}}
& \tb{No Mem.} & \tb{43.28} & \tb{21.67} & \tb{61.94} & \tb{42.30} \\
& \tb{G-Mem. (Shared)} & \tb{44.03} & \tb{21.67} & \tb{63.43} & \tb{43.04} \\
& \tb{LEGOMem (Role-view)} & \tb{45.52} & \tb{21.67} & \tb{62.69} & \tb{43.29} \\
& \tb{DECENT. (Local)} & \secondcell{55.22} & \secondcell{23.33} & \bestcell{76.12} & \secondcell{51.56} \\
& \tb{RoMem (ours)} & \bestcell{71.64} & \bestcell{25.00} & \secondcell{68.66} & \bestcell{55.10} \\
\bottomrule
\end{tabular*}
}
\caption{Cross-framework results on the G-Memory benchmark. We report scores on ALFWorld (ALF), PDDL, FEVER (FEV), and their average. Best results are bolded and second-best results are underlined.}
\label{tab:framework_gmemory}
\end{table}

\crcchange{Table~{\ref{tab:framework_gmemory}} shows that RoMem achieves the highest average score under all three frameworks, exceeding the strongest baselines by 9.38, 7.81, and 3.54 points, respectively, and leading in eight of nine settings. On AutoGen--ALFWorld, all three memory baselines score below No Memory. Acting on advice that mismatches the current state wastes a step in the lead agent's limited budget. RoMem retrieves context matched to the agent's role and current state. On MacNet--FEVER, RoMem trails DECENTMEM (68.66 vs. 76.12): compared with DECENTMEM's separate agent-local memories, RoMem's cross-agent historical context may distract from current evidence during judgment aggregation. Memory effectiveness thus depends on both the task and collaboration workflow.}

\begin{figure*}[t]
    \centering
    \includegraphics[width=\textwidth]{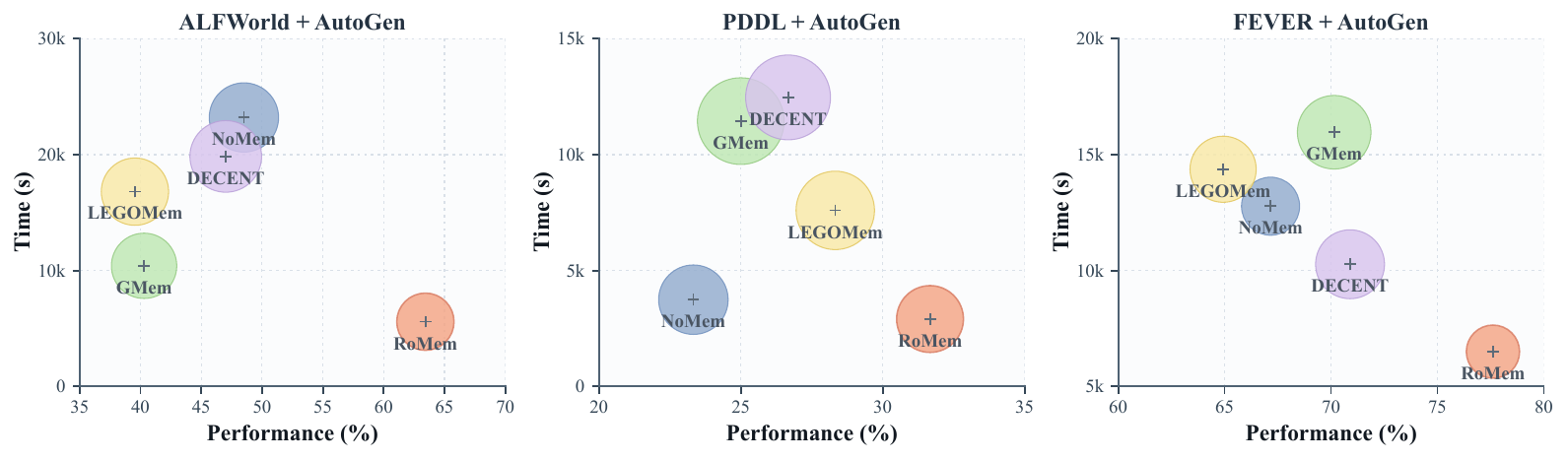}
    \caption{Performance-efficiency trade-offs under AutoGen on ALFWorld, PDDL, and FEVER. The x-axis shows task performance, the y-axis shows runtime, and bubble size denotes token consumption.}
    \label{fig:romem_main_3panels}
\end{figure*}

\paragraph{Efficiency Analysis.} Figure~\ref{fig:romem_main_3panels} shows that \method{} achieves the highest performance on all three AutoGen tasks with less runtime and fewer tokens than the compared memory methods. On ALFWorld, \method{} scores 63.43 with $5.59\times10^3$ seconds and 3.88M tokens, versus 48.51, $23.20\times10^3$ seconds, and 6.64M tokens for No Memory. Runtime covers end-to-end evaluation, and token usage includes prompt and completion tokens. Detailed accounting and results for six additional DyLAN and MacNet settings are provided in Appendices~M and~L, respectively.

\begin{table}[t]
\centering
\setlength{\tabcolsep}{3.5pt}
\renewcommand{\arraystretch}{1.08}
{\small
\begin{tabular}{@{}lccccc@{}}
\toprule
\textbf{Variant} & \textbf{Seg.} & \textbf{Graph} & \textbf{Pri.} & \textbf{Pair.} & \textbf{Sub.} \\
\midrule
\tb{No Memory} & \tb{$\times$} & \tb{$\times$} & \tb{$\times$} & \tb{$\times$} & \tb{$\times$} \\
\tb{+ Segment} & \tb{$\checkmark$} & \tb{$\times$} & \tb{$\times$} & \tb{$\times$} & \tb{$\times$} \\
\tb{+ SegmentGraph} & \tb{$\checkmark$} & \tb{$\checkmark$} & \tb{$\times$} & \tb{$\times$} & \tb{$\times$} \\
\tb{+ Private} & \tb{$\checkmark$} & \tb{$\checkmark$} & \tb{$\checkmark$} & \tb{$\times$} & \tb{$\times$} \\
\tb{+ Pairwise} & \tb{$\checkmark$} & \tb{$\checkmark$} & \tb{$\checkmark$} & \tb{$\checkmark$} & \tb{$\times$} \\
\tb{Full \method{}} & \tb{$\checkmark$} & \tb{$\checkmark$} & \tb{$\checkmark$} & \tb{$\checkmark$} & \tb{$\checkmark$} \\
\bottomrule
\end{tabular}
}
\caption{Component configurations for the cumulative ablation study. Seg., Pri., Pair., and Sub. denote role-owned segments, private insights, pairwise insights, and subteam insights, respectively.}
\label{tab:ablation_variants}
\end{table}

\begin{table}[t]
\centering
\setlength{\tabcolsep}{3.5pt}
\renewcommand{\arraystretch}{1.08}
{\small
\begin{tabular}{@{}lccc@{}}
\toprule
\textbf{Variant} & \textbf{DB TS} & \textbf{DB CS} & \textbf{MacNet-ALF} \\
\midrule
\tb{No Memory} & \tb{38.00} & \tb{51.10} & \tb{43.28} \\
\tb{+ Segment} & \tb{62.00} & \tb{62.15} & \tb{50.00} \\
\tb{+ SegmentGraph} & \tb{64.00} & \tb{64.72} & \tb{56.72} \\
\tb{+ Private} & \tb{66.00} & \tb{61.97} & \tb{69.40} \\
\tb{+ Pairwise} & \tb{68.00} & \tb{62.81} & \tb{70.15} \\
\tb{Full \method{}} & \tb{74.00} & \tb{56.40} & \tb{71.64} \\
\bottomrule
\end{tabular}
}
\caption{Cumulative ablation results on Database and MacNet-ALFWorld.}
\label{tab:ablation_combined}
\end{table}

\paragraph{Ablation Study.} \crcchange{Tables~{\ref{tab:ablation_variants}}--{\ref{tab:ablation_combined}} summarize the cumulative ablation configurations and results. Adding role-owned segments, SegmentGraph, and private, pairwise, and subteam insights progressively improves Database TS and MacNet--ALFWorld performance, with full RoMem reaching 74.00 and 71.64, respectively.} \crcchange{Database CS follows a different trend because it averages planning and communication scores, with zero communication scores assigned to rounds without explicit exchanges. From the SegmentGraph variant to full RoMem, the proportion of such rounds increases from 47.30\% to 70.67\%, and the communication score drops from 47.32 to 23.56. CS therefore falls from 64.72 to 56.40, while planning improves and TS rises from 64.00 to 74.00. Leave-one-component-out results are provided in Appendix~H.}

\begin{figure}[t]
    \centering
    \includegraphics[width=\columnwidth]{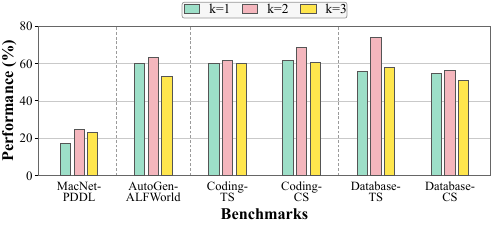}
    \caption{Sensitivity to the number of retrieved role-private segments (top-$k$).}
    \label{fig:topk_sensitivity}
\end{figure}

\begin{figure}[t]
    \centering
    \includegraphics[width=\columnwidth]{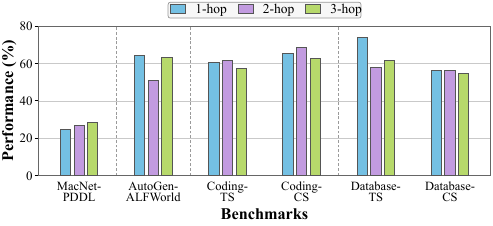}
    \caption{Sensitivity to the maximum SegmentGraph retrieval depth.}
    \label{fig:hops_sensitivity}
\end{figure}

%
%

\paragraph{Sensitivity Analysis.} Figure~\ref{fig:topk_sensitivity} examines the number of retrieved role-private segments. Top-$k=2$ performs best across all four tested settings, reaching 25.00 on MacNet-PDDL and 63.43 on AutoGen-ALFWorld, while also achieving the highest Coding and Database scores. Increasing top-$k$ to 3 consistently reduces performance, suggesting that additional segments may introduce weakly relevant context.

Figure~\ref{fig:hops_sensitivity} examines SegmentGraph retrieval depth. The optimal depth varies by task: MacNet-PDDL improves from 25.00 at one hop to 28.33 at three hops, whereas Coding performs best at two hops and Database TS peaks at one hop. AutoGen-ALFWorld also shows a non-monotonic trend. Thus, deeper expansion does not consistently improve performance, supporting bounded retrieval of collaboration context.

\section{Conclusion}

We introduced \method, which stores agent-owned records, preserves typed collaboration traces through SegmentGraph, and evolves evidence-grounded multi-scope insights. Across both benchmarks, \method scores 67.94 overall, exceeding the strongest baseline by 5.69 points and ranking first in eight of nine cross-framework settings. These results support aligning MAS memory organization with the ownership and connectivity structure of collaboration. By separating raw evidence, collaboration structure, and reusable experience, \method supports controlled cross-agent reuse without flattening team histories. Future work will study adaptive graph construction and scope selection under changing team compositions.

\section*{Acknowledgments}
This work was supported by the National Natural Science Foundation of China
(U2241212, 62461146205, 62602108).

\bibliography{references}
\clearpage
\appendix
\setcounter{secnumdepth}{1}
\graphicspath{{supplementary_appendix/}}
\section{Related Work}

\textbf{Single-agent memory and memory evolution.}
Early research on LLM agent memory studies how an individual agent stores, retrieves, reflects on, and reuses past experience through long-term memory, reflection, and external retrieval~\cite{generativeagents2023,reflexion2023,memorybank2024,memgpt2023,mem02025}. Recent work further turns workflows or trajectory-local lessons into reusable skills~\cite{awm2024,memskill2026,trace2skill2026}, while faithfulness studies show that condensed experience may be ignored or misused when detached from concrete evidence~\cite{faithful2026}. These works mainly target individual-agent memory, leaving collaborative memory across agents less explored.

\noindent\textbf{Memory in LLM-based multi-agent systems.}
LLM-based multi-agent systems coordinate multiple agents through different roles, tools, and communication protocols, and have become an important paradigm for complex problem solving~\cite{autogen2023,camel2023,metagpt2024,chatdev2024,dylan2023}. As these systems move from isolated tasks to continual task streams, memory is no longer only a context cache for individual agents, but increasingly a mechanism for preserving and reusing collaborative experience in MAS.

Existing MAS memory work can be grouped by how collaborative histories are organized and exposed to agents. \emph{Shared or task-level memory} stores past collaborative histories as task-level units, structured trajectories, indexes, or distilled workflows and skills for reuse~\cite{gmemory2025,memindex2025,memcollab2026,pancake2026}. \emph{View-based or role-aware memory} retains shared histories or derived memory units, but provides role-aware, subtask-aware, topology-aware, or security-aware views to different agents~\cite{legomem2026,latentmem2026,topology2026,multiagentmemoryarch2026}. \emph{Decentralized or agent-local memory} maintains separate agent-side stores, allowing each agent to update and retrieve its own memory without unrestricted global sharing~\cite{llmamem2026,decentmem2026}. Together, these studies advance MAS memory through task-level reuse, differentiated views, and decentralized storage.

\section{Additional MAS Setup Details}

This section provides the detailed MAS configurations used in our experiments, including the agent roles, communication protocols, and memory injection points for AutoGen, DyLAN, and MacNet. For G-Memory tasks, we follow the original task definitions and evaluation metrics, but construct our own MAS setups to support richer multi-agent collaboration.

\paragraph{Task-specific MAS workflow instantiations.}
To ensure that the comparison focuses on the memory mechanism, we follow the task definitions and evaluation metrics used by G-Memory, but do not directly reuse its original MAS architectures. In the original G-Memory experiments, AutoGen, DyLAN, and MacNet are mainly used as generic MAS frameworks, where agents often play broad solver-style roles or form shallow candidate networks. In contrast, we instantiate task-specific collaborative workflows for ALFWorld, PDDL, and FEVER under each MAS framework. Each agent or node is assigned a more explicit task role, such as search, operation, repair, state analysis, goal regression, evidence retrieval, and verdict generation. This design preserves the interaction paradigm of each MAS framework while making the collaboration process contain clearer role division, information handoff, and final decision flow.

\begin{figure*}[t]
    \centering
    \includegraphics[width=\textwidth]{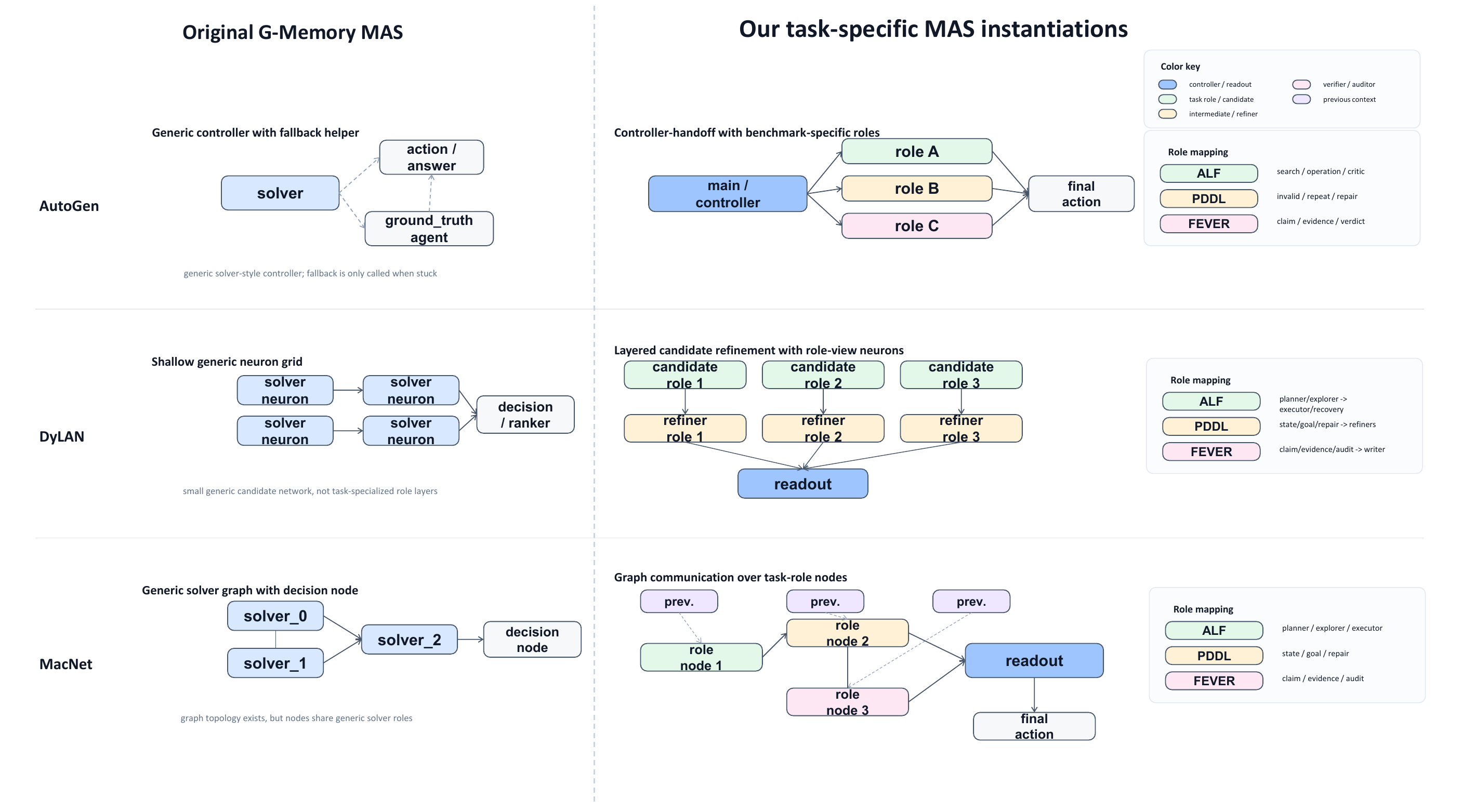}
    \caption{Comparison between the original G-Memory MAS setups and our task-specific MAS workflow instantiations. The left side shows the more generic AutoGen, DyLAN, and MacNet configurations used by G-Memory, while the right side shows our task-specific role division and communication flows for ALFWorld, PDDL, and FEVER. Different colors denote different functional node or role types.}
    \label{fig:appendix_mas_workflow}
\end{figure*}

Figure~\ref{fig:appendix_mas_workflow} illustrates this difference. The left side shows the more generic MAS configurations used in the original G-Memory setting, while the right side shows our task-specific MAS instantiations under the same framework families. The color key indicates different functional node types, and the role mapping boxes specify how ALFWorld, PDDL, and FEVER are instantiated in each framework.

\paragraph{Baseline adaptation and fairness.}
All memory baselines are evaluated inside the same task-specific MAS workflows described above. That is, for a given framework-task setting, the agent roles, system prompts, communication flow, task order, backbone model, decoding setup, and maximum interaction budget are shared across methods; only the memory storage, retrieval, update, and injection components are replaced. No Memory disables cross-task memory retrieval and update. G-Memory is adapted as a shared-memory baseline following the released benchmark/codebase interface and its shared successful-experience retrieval design. LEGOMem and DECENTMEM are implemented at the memory-module level following their reported memory organization: LEGOMem stores successful collaborative experience as full-task and role/subtask memories for role-aware injection, while DECENTMEM maintains agent-local decentralized memory fragments. MetaGPT is used as a shared workflow-memory/framework baseline where applicable. \crcchange{For retrieval fairness, we use common retrieval counts and prompt budgets whenever the compared methods expose comparable knobs, and we do not tune method-specific hyperparameters separately on the evaluation task set.} Therefore, the reported G-Memory benchmark results should be interpreted as comparisons among memory methods under our unified task-specific MAS workflows, rather than as a direct numerical comparison with the original G-Memory paper.

\section{Implementation Details of \method{}}

This section describes how \method{} operationalizes the main procedures introduced in the paper. Our experiments include two implementation lines: the MARBLE implementation, which provides a general segment recorder and insight miners, and the G-Memory-style implementation, which instantiates the same organization principle for ALFWorld, PDDL, and FEVER under AutoGen, DyLAN, and MacNet. Across both lines, \method{} follows the same abstraction: owner-attributed segments, explicit collaboration traces, scoped insight evolution, and budgeted memory injection.

\paragraph{Segment construction.}
\method{} constructs memory from structured MAS execution records rather than storing a full dialogue transcript as a shared history. We view a task execution trace as a sequence of observable execution records
\begin{equation}
    \tau^q = (r_1, r_2, \ldots, r_T),
\end{equation}
where each record may contain a role identity, an assignment, a proposal, an action, an observation, a message, or an evaluation signal. A segment is represented as
\begin{equation}
    s = \langle id, owner, type, input, process, output, ptr\rangle ,
\end{equation}
where $owner(s)$ is the agent or role that produced the corresponding record and $ptr$ keeps a pointer to the original task or stored artifact when the raw content is too long to inject.

The concrete parser depends on the benchmark and framework. In the MARBLE implementation, segments are constructed from planner assignments, agent work results, and agent conversation slices. In the G-Memory-style experiments, PDDL segments are built from main-solver decisions, helper or recovery decisions, DyLAN role candidates, and readout selections; ALFWorld MacNet segments are built from planner, explorer, executor proposals and the decision node; and FEVER segments are built from role-specific claim analysis, evidence retrieval, contradiction auditing, and verdict-writing records. In all cases, the raw memory owned by agent $a_i$ is
\begin{equation}
    \mathcal{M}^{raw}_i = \{s \mid owner(s)=a_i\}.
\end{equation}
Thus, the basic storage unit is not a task-level transcript, but a role-owned segment card with compact fields such as owner, role, proposed or executed action, observation brief, outcome, and reusable evidence.

\paragraph{SegmentGraph construction.}
For each task, \method{} constructs a SegmentGraph
\begin{equation}
    G^q_{\mathrm{seg}} = (V^q, B^q),
\end{equation}
where $V^q=\{v_s\mid s\in \mathcal{S}^q\}$ contains one node for each owner-attributed segment, and $B^q$ stores typed collaboration traces. The graph edges are primarily generated from explicit workflow structure in the execution log:
\begin{equation}
    B^q =
    B_{assign}
    \cup B_{revise}
    \cup B_{comm}
    \cup B_{select}
    \cup B_{next}.
\end{equation}
For MARBLE, these edges include planner-to-work assignment, work-to-next-plan revision, work-to-conversation, and conversation-to-work links. For PDDL and ALFWorld in the G-Memory-style implementation, edges connect main decisions to recovery decisions, previous executed steps to later decisions, role proposals to readout nodes, selected proposals to executed actions, and consecutive readout steps. For FEVER, role paths and evidence handoffs constitute a lightweight task-specific instantiation of SegmentGraph relations; the retrieval unit is stored as compact graph-derived cards rather than a separately queried persistent graph database.

After the raw edges are built, \method{} derives compact edge annotations or graph hints, such as assignment, recovery, proposal-to-readout, selected-action, temporal-next, handoff, verification, or critique evidence. This means the graph is not created by asking an LLM to freely hallucinate dependencies from the whole transcript. Instead, the graph starts from explicit MAS execution traces, and any semantic label is treated as a compact interpretation of an already observed relation.

\paragraph{Insight extraction and evolution.}
\method{} evolves experience from evidence packs rather than from an unstructured task summary. We use three scopes:
\begin{align}
    P_i
    &= \{s \in \mathcal{S} \mid owner(s)=a_i\},\\
    P_{ij}
    &= \{s,e \mid s \sim a_i/a_j,\ e:a_i \leftrightarrow a_j\},\\
    P_U
    &= \{s,e \mid owner(s)\in U,\ |U|\geq 3\},
\end{align}
where $P_i$, $P_{ij}$, and $P_U$ denote private, pairwise, and subteam evidence packs. Each extracted insight is stored as
\begin{equation}
    \begin{aligned}
    \iota=\langle&
    \mathrm{content},\mathrm{scope},\mathrm{trigger},\\
    &\mathrm{recommendation},\mathrm{evidence},\\
    &\mathrm{confidence},\mathrm{support}
    \rangle .
    \end{aligned}
\end{equation}

The MARBLE implementation uses LLM-based miners for private, pairwise, and subteam insights, followed by validators that reject unsupported or low-quality candidates. The G-Memory-style implementation uses benchmark-specific parsers and update modules to map different benchmark logs into the same insight schema: PDDL and ALFWorld provide role, coordination, and readout/team evidence from recent segment graphs, while FEVER provides role-specific evidence cards for private, pairwise, and team-level memory. In both implementations, raw segments and SegmentGraphs are updated after every completed task, whereas the insight miners, validators, and merge procedures are invoked once every five completed tasks.

In both implementations, a candidate insight must satisfy three checks:
\begin{equation}
    \begin{aligned}
    valid(\iota)=&
    \mathbb{I}[support(\iota)>0]\cdot\\
    &\mathbb{I}[\mathrm{scopeOK}(\iota)]\cdot\\
    &\mathbb{I}[\mathrm{qualityOK}(\iota)].
    \end{aligned}
\end{equation}
Valid candidates are inserted as new records or merged with compatible existing insights when their scopes, triggers, and recommendations are compatible. The merge operation preserves the union of source tasks and source segments:
\begin{equation}
    evidence(\iota') = evidence(\iota_a)\cup evidence(\iota_b).
\end{equation}
The confidence field is used as a bounded ranking signal rather than as a learned probability. In the MARBLE line, LLM-extracted insights provide an initial confidence in $[0,1]$, validators reject invalid values, and merged insights are updated according to additional supporting tasks. In the G-Memory-style line, confidence is estimated from evidence support and, when available, success/failure consistency. In both lines, repeated support increases ranking priority, while contradiction, low support, or scope mismatch keeps an insight inactive or lowers its chance of being injected.
Therefore, the evolved memory remains connected to concrete owner-attributed segments and collaboration traces.

\paragraph{Retrieval and budget control.}
At inference time, each agent receives a bounded memory context assembled from owner-private segment memories, graph hints, private insights, and pairwise or subteam insights involving the current role. Access control is first applied at the owner level:
\begin{equation}
    Access(a_i,s)=1 \Longleftrightarrow owner(s)=a_i,
\end{equation}
while pairwise and subteam insights are readable only when $a_i$ participates in the corresponding pair or team scope. Candidate records are then ranked by task relevance and evidence strength. For MARBLE insight retrieval, the implementation uses
\begin{equation}
    \begin{aligned}
    score(m,q)=&
    sim(m,q)+0.05\,conf(m)\\
    &+0.005\,\min(support(m),20),
    \end{aligned}
\end{equation}
where $sim(m,q)$ is embedding similarity, $conf(m)\in[0,1]$ is the insight confidence, and $support(m)$ is the number of supporting tasks or segments. In MARBLE, merged insights use an active support threshold of 2 and a confidence cap of 0.95; in the G-Memory-style implementation, confidence is kept as a bounded support-based ranking field.

\begin{figure*}[t]
    \centering
    \includegraphics[width=\textwidth]{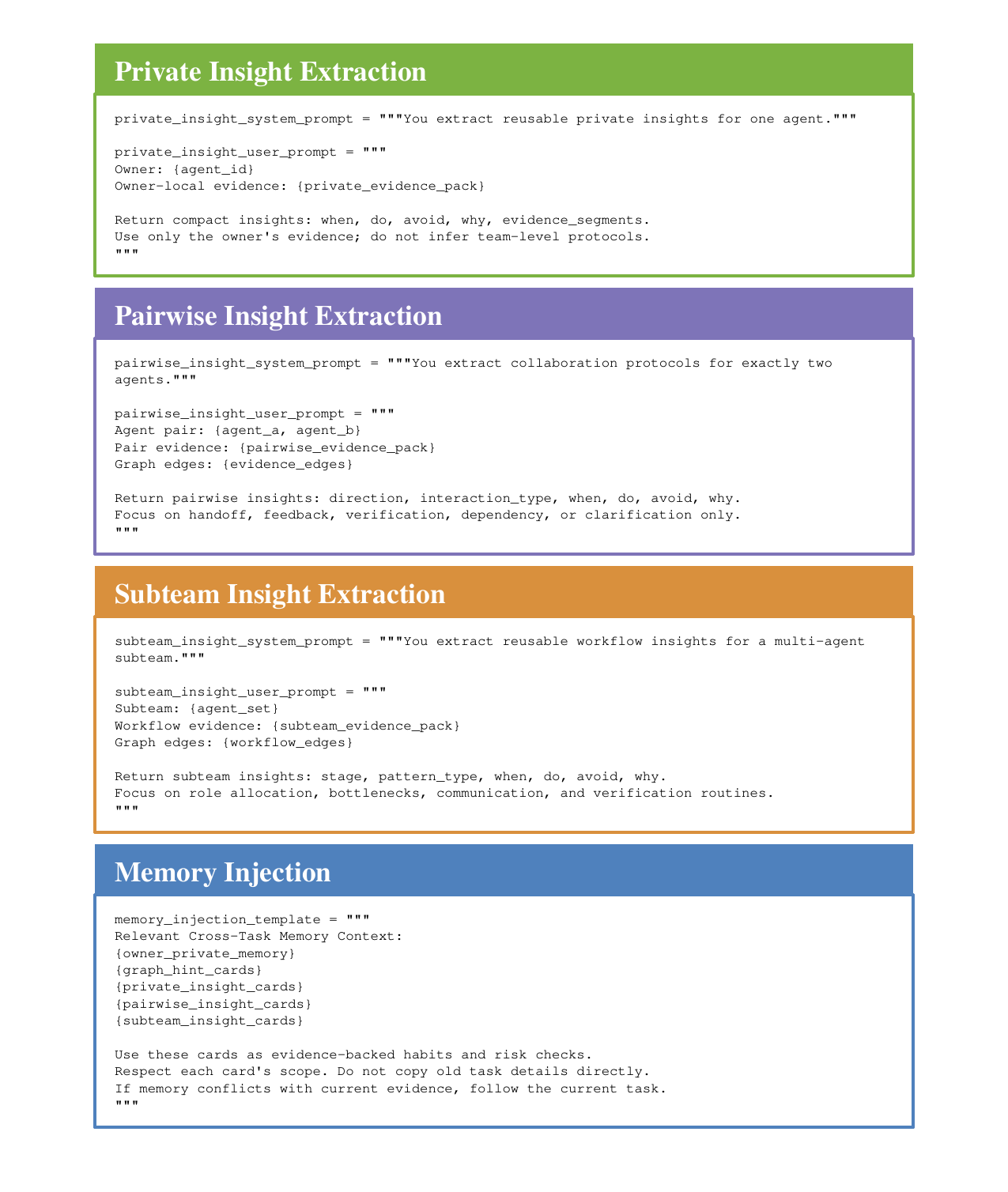}
    \caption{Abstract prompt templates used by \method{} for private, pairwise, and subteam insight extraction, together with the memory injection template used during inference.}
    \label{fig:appendix_prompt_templates}
\end{figure*}

The injected context is finally clipped by top-$k$ and character-budget constraints:
\begin{equation}
    \begin{aligned}
    C_i(q)=Clip_B(&TopK(\mathcal{M}^{raw}_i)\\
    &\cup TopK(\mathcal{R}^{graph}_i)\\
    &\cup TopK(\mathcal{I}^{pri}_i)\\
    &\cup TopK(\mathcal{I}^{pair}_i)\\
    &\cup TopK(\mathcal{I}^{sub}_i)).
    \end{aligned}
\end{equation}
Only compact cards, graph hints, relation types, outcomes, and evidence pointers are injected; non-owner raw content is not exposed as a full transcript. Figure~\ref{fig:appendix_prompt_templates} shows the abstract prompt-card templates used for scoped insight extraction and memory injection.

\paragraph{Implementation details for core procedures.}
Table~\ref{tab:appendix_core_details} summarizes how the main procedures in Algorithm~1 of the main paper are instantiated in our experiments. These details are intended to make \method{} reproducible while allowing the implementation to adapt to different MAS logs.

\begin{table*}[t]
\centering
\setlength{\tabcolsep}{4pt}
\renewcommand{\arraystretch}{1.12}
{\small
\begin{tabular}{@{}p{0.19\textwidth}p{0.36\textwidth}p{0.36\textwidth}@{}}
\toprule
\textbf{Procedure} & \textbf{Implementation detail} & \textbf{Instantiation in experiments} \\
\midrule
Segment boundary &
A new segment is created when the execution log exposes a role-owned decision or record with a coherent input-process-output structure. Long outputs are compressed into a brief plus pointer. &
MARBLE: planner assignment, agent work result, and conversation slice. PDDL: main-solver decision, helper/recovery decision, DyLAN candidate, and readout. ALFWorld MacNet: planner/explorer/executor proposal and decision node. FEVER: claim analysis, evidence retrieval, contradiction audit, and verdict writing. \\
\midrule
Owner assignment &
The owner is copied from the producing agent or role field in the execution log. If a framework uses nodes rather than named agents, the node role is mapped to an owner identifier. &
Examples include \texttt{main\_solver}, recovery helper roles, DyLAN role candidates, MacNet planner/explorer/executor/readout nodes, and FEVER analyst/retriever/auditor/writer roles. \\
\midrule
Edge construction &
Edges are generated from explicit workflow signals. We do not freely add LLM-inferred edges from the whole transcript. Semantic labels summarize observed edges. &
Edges include assignment, recovery-for, proposal-to-readout, selected-action, temporal-next, work-to-conversation, and conversation-to-work. FEVER uses role paths and evidence handoff cues for team memory and sufficiency checks. \\
\midrule
Insight validation &
Validation keeps candidates that have supporting source tasks or segments, match the declared scope, and describe reusable content rather than one-off task details. &
Private insights use owner-local evidence; pairwise insights involve the corresponding pair; subteam insights involve a team/readout/workflow pattern. Empty, unsupported, invalid-confidence, or scope-inconsistent candidates are rejected or kept inactive. \\
\midrule
Insight merge &
The merge step groups candidates by scope, role/pair/subteam identity, trigger similarity, and recommendation compatibility. &
Merged insights preserve the union of source tasks, source segments, and graph evidence. Confidence and support statistics are updated from the merged evidence. \\
\midrule
Retrieval and injection &
Memory is filtered by access scope, ranked by relevance and evidence strength, then injected as compact cards under a fixed budget. &
The prompt order is owner-private segment memory, graph hint, private insight, and pairwise/subteam insight. \crcchange{Sensitivity to top-$k$ and graph hops is reported in the main paper.} \\
\bottomrule
\end{tabular}
}
\caption{Implementation details for the main \method{} procedures.}
\label{tab:appendix_core_details}
\end{table*}

For validation, we define the three checks in the validation equation above as follows. \emph{Supported} means that the record contains non-empty source-task or source-segment evidence, and, when available, graph-edge or outcome evidence. \emph{Scope-consistent} means that the evidence can be read under the declared private, pairwise, or subteam scope. \emph{Reusable} means that the insight describes a transferable condition-action pattern, such as when to preserve a solved subgoal, how to arbitrate conflicting role proposals, or when to request more evidence, rather than copying old object identifiers, file names, or one-step commands. We therefore treat prompts in Figure~\ref{fig:appendix_prompt_templates} as constrained extraction templates: they require explicit evidence fields and scope labels, and the validation module decides whether the output becomes active memory.

For retrieval, the ranking score above is instantiated with the signals available in each benchmark. Private raw memories are first filtered by owner and then ranked by task similarity. Graph hints are generated from the retrieved segment cards and their workflow-derived neighboring records. Insight memories are first filtered by scope and then ranked by relevance, confidence, and support. The resulting memory context is clipped before injection, so a retrieved memory affects the agent through fields such as role, trigger, recommendation, relation type, outcome, and evidence pointer rather than through unrestricted access to historical raw logs.

\section{Prompt Templates}

This section reports the abstract prompt templates used by \method{} for scoped insight extraction and memory injection. We report abstract templates because task-specific role prompts and parser wrappers differ across benchmarks. The concrete implementation keeps these task-specific prompts and parsers separate from the shared memory templates.

The first three templates correspond to private, pairwise, and subteam insight extraction. Each template receives an evidence pack rather than an unrestricted global transcript, and asks the model to output compact fields such as trigger, recommendation, caution, rationale, and evidence identifiers. The memory injection template is used during inference to concatenate owner-private memory, graph hints, private insight cards, and pairwise/subteam cards under the access and budget constraints described above.

\section{\crcchange{Controlled Access and Reconstruction Tests}}

\crcchange{We evaluate participant-scope enforcement and non-owner reconstruction of raw-record details. Removing the insight participant-scope restriction yields scope violations in 4 of 10 cases, compared with 0 of 10 when the restriction is retained. For reconstruction, non-owners answer 20 detail questions about 10 raw records. Graph views alone yield 0 fully correct and 2 partially correct answers; adding permitted insights yields 1 fully correct and 1 partially correct answer. Providing the raw records yields 20 fully correct answers. These results demonstrate participant-scope enforcement and reduced recovery of the tested raw-record details.}

\section{\crcchange{Additional Baseline Comparisons}}

\crcchange{We additionally compare RoMem with LatentMem~\mbox{\cite{latentmem2026}} and MemCollab~\mbox{\cite{memcollab2026}}. The LatentMem comparison uses Qwen3-8B under AutoGen on ALFWorld, PDDL, and FEVER. The MemCollab comparison uses DeepSeek-V4-Flash on the MARBLE Database task and AutoGen--ALFWorld. Each comparison includes No Memory and RoMem under the corresponding backbone and task setting.}

\begin{table}[t]
\centering
\setlength{\tabcolsep}{4pt}
\begin{tabular}{@{}lccc@{}}
\toprule
\crcchange{Method} & \crcchange{ALFWorld} & \crcchange{PDDL} & \crcchange{FEVER} \\
\midrule
\crcchange{No Memory} & \crcchange{35.07} & \crcchange{10.00} & \crcchange{70.15} \\
\crcchange{LatentMem} & \crcchange{38.81} & \crcchange{13.33} & \crcchange{73.13} \\
\crcchange{RoMem} & \crcchange{39.55} & \crcchange{15.00} & \crcchange{77.61} \\
\bottomrule
\end{tabular}
\caption{\crcchange{Comparison with LatentMem under AutoGen using Qwen3-8B.}}
\label{tab:appendix_latentmem}
\end{table}

\begin{table}[t]
\centering
\setlength{\tabcolsep}{4pt}
\begin{tabular}{@{}lccc@{}}
\toprule
\crcchange{Method} & \crcchange{DB TS} & \crcchange{DB CS} & \crcchange{AutoGen--ALF} \\
\midrule
\crcchange{No Memory} & \crcchange{38.00} & \crcchange{51.10} & \crcchange{48.51} \\
\crcchange{MemCollab} & \crcchange{52.00} & \crcchange{40.47} & \crcchange{55.97} \\
\crcchange{RoMem} & \crcchange{74.00} & \crcchange{56.40} & \crcchange{63.43} \\
\bottomrule
\end{tabular}
\caption{\crcchange{Comparison with MemCollab using DeepSeek-V4-Flash. DB denotes MARBLE Database; ALF denotes ALFWorld.}}
\label{tab:appendix_memcollab}
\end{table}

\crcchange{As shown in Table~{\ref{tab:appendix_latentmem}}, RoMem exceeds LatentMem by 0.74, 1.67, and 4.48 points on ALFWorld, PDDL, and FEVER, respectively. In Table~{\ref{tab:appendix_memcollab}}, RoMem exceeds MemCollab by 22.00 and 15.93 points on Database TS and CS, respectively, and by 7.46 points on AutoGen--ALFWorld. These comparisons use different backbones and task settings and are interpreted separately.}

\section{\crcchange{Results with Additional LLM Backbones}}
\crcchange{We additionally evaluate the compared methods using Qwen3.8 Flash and GPT-5.6 Luna under AutoGen on ALFWorld, PDDL, and FEVER. Table~{\ref{tab:appendix_backbones}} reports the results. RoMem achieves the highest score among the compared methods in all six backbone--task settings.}

\begin{table*}[t]
\centering
\setlength{\tabcolsep}{6pt}
\begin{tabular}{@{}lcccccc@{}}
\toprule
& \multicolumn{3}{c}{\crcchange{Qwen3.8 Flash}} & \multicolumn{3}{c}{\crcchange{GPT-5.6 Luna}} \\
\cmidrule(lr){2-4}\cmidrule(lr){5-7}
\crcchange{Method} & \crcchange{ALFWorld} & \crcchange{PDDL} & \crcchange{FEVER} & \crcchange{ALFWorld} & \crcchange{PDDL} & \crcchange{FEVER} \\
\midrule
\crcchange{No Memory} & \crcchange{54.48} & \crcchange{40.00} & \crcchange{53.73} & \crcchange{52.24} & \crcchange{15.00} & \crcchange{64.93} \\
\crcchange{MetaGPT} & \crcchange{52.24} & \crcchange{45.00} & \crcchange{55.22} & \crcchange{50.00} & \crcchange{16.67} & \crcchange{66.42} \\
\crcchange{G-Memory} & \crcchange{52.99} & \crcchange{38.33} & \crcchange{59.70} & \crcchange{47.76} & \crcchange{15.00} & \crcchange{70.90} \\
\crcchange{LEGOMem} & \crcchange{53.73} & \crcchange{45.00} & \crcchange{56.72} & \crcchange{48.51} & \crcchange{28.33} & \crcchange{64.18} \\
\crcchange{DECENTMEM} & \crcchange{54.48} & \crcchange{40.00} & \crcchange{55.97} & \crcchange{53.73} & \crcchange{20.00} & \crcchange{67.16} \\
\crcchange{RoMem} & \crcchange{69.40} & \crcchange{50.00} & \crcchange{60.45} & \crcchange{54.48} & \crcchange{33.33} & \crcchange{75.37} \\
\bottomrule
\end{tabular}
\caption{\crcchange{Results with two additional LLM backbones under AutoGen on ALFWorld, PDDL, and FEVER.}}
\label{tab:appendix_backbones}
\end{table*}

\section{\crcchange{Leave-One-Component-Out Ablation}}

\crcchange{To complement the cumulative ablations in the main paper, Table~{\ref{tab:appendix_leave_one_out}} reports leave-one-component-out results on MARBLE Database and MacNet--ALFWorld, together with No Memory and full RoMem. The variants are denoted by -SegR, -GraphR, -Private, -Pairwise, and -Subteam.}

\begin{table}[t]
\centering
\setlength{\tabcolsep}{4pt}
\begin{tabular}{@{}lccc@{}}
\toprule
\crcchange{Variant} & \crcchange{DB TS} & \crcchange{DB CS} & \crcchange{MacNet--ALF} \\
\midrule
\crcchange{No Memory} & \crcchange{38.00} & \crcchange{51.10} & \crcchange{43.28} \\
\crcchange{-SegR} & \crcchange{60.00} & \crcchange{58.92} & \crcchange{64.93} \\
\crcchange{-GraphR} & \crcchange{52.00} & \crcchange{58.30} & \crcchange{61.19} \\
\crcchange{-Private} & \crcchange{63.00} & \crcchange{62.94} & \crcchange{59.70} \\
\crcchange{-Pairwise} & \crcchange{58.00} & \crcchange{56.12} & \crcchange{60.45} \\
\crcchange{-Subteam} & \crcchange{68.00} & \crcchange{62.81} & \crcchange{70.15} \\
\crcchange{Full RoMem} & \crcchange{74.00} & \crcchange{56.40} & \crcchange{71.64} \\
\bottomrule
\end{tabular}
\caption{\crcchange{Leave-one-component-out ablations on MARBLE Database (DB) and MacNet--ALFWorld (ALF).}}
\label{tab:appendix_leave_one_out}
\end{table}

\crcchange{All five ablated variants score below full RoMem on Database TS and MacNet--ALFWorld. Database CS follows a different pattern: four variants score higher than full RoMem, while removing pairwise insights slightly lowers CS from 56.40 to 56.12. Thus, the task-performance benefits are not accompanied by consistent improvements in the coordination metric.}

\section{\crcchange{Team and Graph Scaling}}

\crcchange{We summarize SegmentGraph sizes from existing Research experiments with 3--22 executing agents. Table~{\ref{tab:appendix_team_scaling}} reports the average numbers of segment nodes and edges for each team size. Edges follow observed execution events rather than all-to-all agent connections. Subteam insights are organized around observed participant sets rather than all possible agent subsets.}

\begin{table}[t]
\centering
\setlength{\tabcolsep}{7pt}
\begin{tabular}{@{}ccc@{}}
\toprule
\crcchange{Agents} & \crcchange{Mean nodes} & \crcchange{Mean edges} \\
\midrule
\crcchange{3} & \crcchange{21.13} & \crcchange{28.74} \\
\crcchange{5} & \crcchange{30.00} & \crcchange{44.67} \\
\crcchange{10} & \crcchange{54.00} & \crcchange{86.00} \\
\crcchange{14} & \crcchange{70.00} & \crcchange{116.00} \\
\crcchange{22} & \crcchange{109.50} & \crcchange{184.50} \\
\bottomrule
\end{tabular}
\caption{\crcchange{SegmentGraph sizes grouped by the number of executing agents in Research experiments.}}
\label{tab:appendix_team_scaling}
\end{table}

\crcchange{We additionally replay subgraphs from two historical 22-agent graphs. As the included team size increases from 3 to 22 agents, graph density decreases from 7.12\% to 1.55\%. With one-hop expansion and at most two graph hints, the measured time per graph expansion increases from 0.0478 ms to 0.0519 ms, an increase of 0.0041 ms. These timings measure local graph expansion rather than end-to-end memory retrieval or inference.}

\section{\crcchange{Edge Typing and Perturbation Robustness}}

\crcchange{We distinguish graph connectivity from semantic relation labels. Connections are derived from observed assignments, message handoffs, and feedback, while the LLM assists with content organization and semantic labeling of some relations rather than deciding whether two segments are connected. Against the original execution records, relation-type labeling achieves a recall of 70.59\%. Semantic labels do not enter neighbor ranking, although they provide context for interpreting retrieved records.}

\crcchange{We separately perturb semantic labels and graph connections. Changing 20\% of the semantic labels leaves neighbor selection unchanged. Removing 20\% of the connections retains 77.52\% of the original retrieved neighbors; adding 20\% retains 72.53\%. These results distinguish the effect of relation-label errors from the effect of missing or additional connections on neighbor retrieval.}

\section{\crcchange{Insight Update Interval and Stale Insights}}

\crcchange{We compare update intervals on the first 60 ALFWorld tasks in their original order. With $B=3$, $5$, and $7$, success rates are 68.33\%, 65.00\%, and 58.33\%, respectively. Smaller intervals incorporate new experience sooner but require more frequent LLM updates; larger intervals delay experience reuse. We use $B=5$ to balance task performance and update frequency.}

\crcchange{During insight updates, new experience is stored and additional supporting tasks are associated with similar existing insights. Retrieval considers task relevance, insight scores, and supporting evidence. Following insight use, successful outcomes increase its score, while failures decrease it; insights below the score threshold are excluded from use. This feedback suppresses outdated or inapplicable insights through reduced relevance and lower scores.}

\section{Additional Efficiency Results}

The main paper reports AutoGen efficiency results. Here we provide additional runtime-token cost versus performance results under DyLAN and MacNet.

\begin{figure*}[t]
    \centering
    \includegraphics[width=\textwidth]{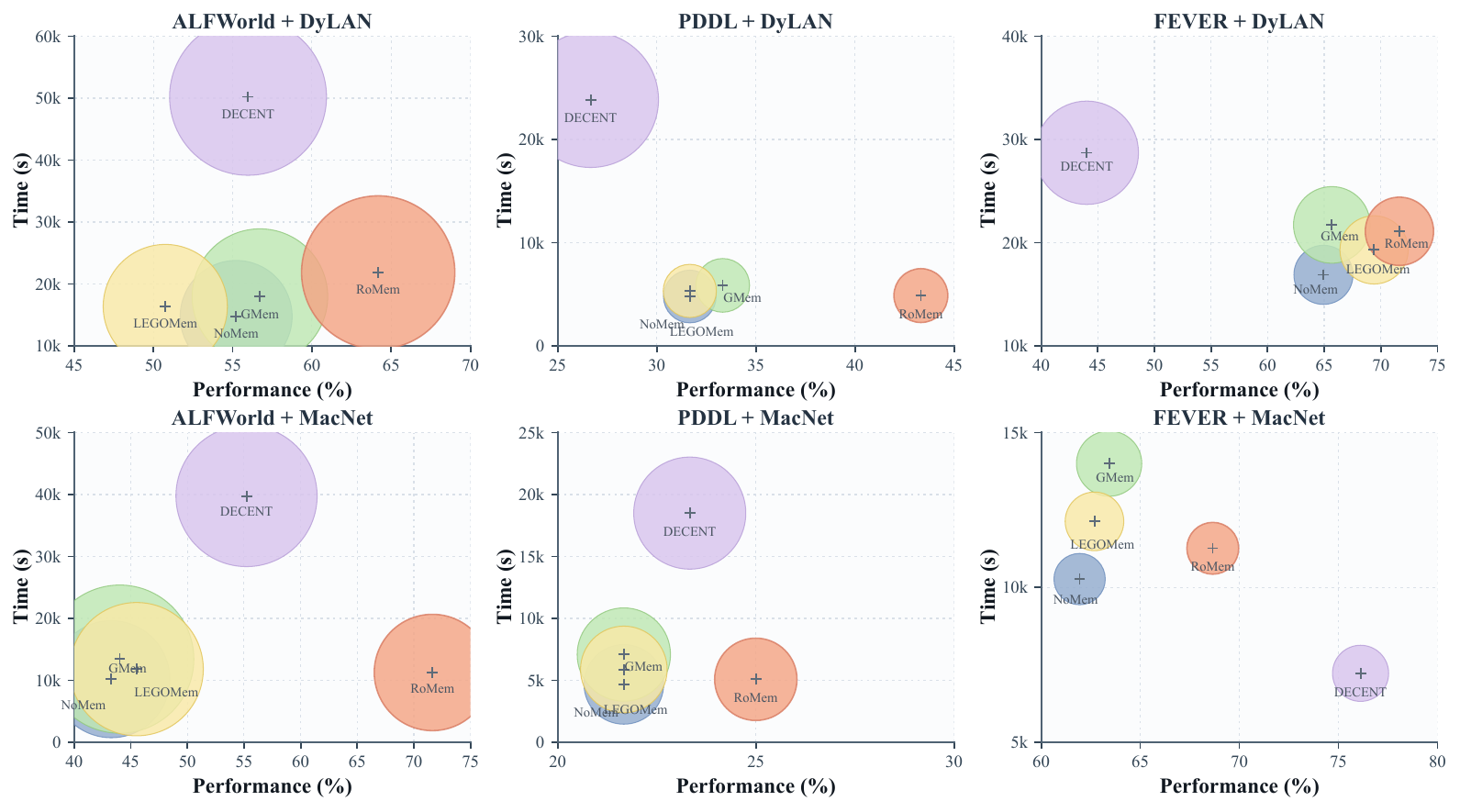}
    \caption{Additional runtime-token cost vs. performance results under DyLAN and MacNet on ALFWorld, PDDL, and FEVER. Bubble size denotes token consumption.}
    \label{fig:appendix_efficiency}
\end{figure*}

\section{Hyperparameters and Experimental Settings}

This section describes the backbone model, interaction budgets, evaluation protocol, and runtime and token accounting.

\paragraph{Backbone model.}
The main comparison experiments use DeepSeek-V4-Flash. In the G-Memory-style code path, the model identifier is \texttt{deepseek-v4-flash}; in the MARBLE code path, the provider-qualified identifier is \texttt{openai/deepseek-v4-flash} for task agents, segment-card generation, private-summary generation, and evaluation. The API endpoint is supplied by the runtime provider configuration, and the experiments do not pin a separate API-version string beyond the model identifier.

\paragraph{Maximum interaction budget.}
For G-Memory-style experiments, the default task-runner setting is \texttt{max\_trials=30} for ALFWorld, PDDL, and FEVER. For MARBLE experiments, the benchmark environment uses \texttt{max\_iterations=5} for Coding and Research, and \texttt{max\_iterations=3} for Database and Bargaining. These limits are shared by all memory methods within the corresponding framework-task setting.

\paragraph{Evaluation protocol and stochasticity control.}
For each framework-task setting, all compared memory methods use the same evaluation task set, task order, maximum trial budget, MAS workflow, and backbone model. We use prequential evaluation rather than a separate memory-building and held-out split. Before task $q$ is executed, each method can retrieve only memory accumulated from completed tasks $1,\ldots,q-1$. The output of task $q$ is evaluated first, after which its execution records and graph are added to memory; consequently, no method can retrieve memory created from the task currently being evaluated. In the G-Memory-style implementation, the task-specific MAS workflows configure agent decoding with temperature $0$. Several workflows further wrap model calls with retry or fallback handling, so an empty or failed response does not change the evaluation protocol for other methods. For MARBLE experiments, we follow the benchmark execution protocol and keep the same task sequence and evaluator across methods. \crcchange{Due to computational cost, the main comparison tables report results from a single complete evaluation run per setting. For selected settings, we conduct two additional complete runs, yielding three independent complete runs in total. We report their mean $\pm$ sample standard deviation here: on Bargaining TS, RoMem achieves $85.19 \pm 0.04$, compared with $85.04 \pm 0.02$ for G-Memory;} on AutoGen--PDDL, RoMem achieves $32.78 \pm 0.96$, compared with $27.78 \pm 0.96$ for LEGOMem. \crcchange{On Coding, RoMem and No Memory achieve TS scores of $61.66 \pm 0.34$ and $53.27 \pm 1.08$, respectively, and CS scores of $68.90 \pm 0.02$ and $68.17 \pm 1.50$, respectively. These repeated runs use seed 42 and the same fixed task order, so the reported standard deviations characterize run-to-run variability under this fixed configuration rather than sensitivity to different seeds or task orders.}

\paragraph{Runtime and token accounting.}
For the efficiency analysis, runtime denotes the end-to-end wall-clock seconds recorded for a completed evaluation run. It includes MAS coordination, environment/tool interaction, inference-time memory retrieval and injection, model-call latency, retry/fallback waiting, API/network waiting, and any memory update performed inside the evaluation loop. It excludes offline post-processing used only to aggregate Excel tables or draw figures. Token usage denotes total API tokens, computed as prompt tokens plus completion tokens accumulated by the LLM wrapper; when the API returns the two fields separately, both are logged and the plotted value is their sum.

\end{document}